\documentclass[12pt]{article}
\renewcommand{\arraystretch}{2} 
\usepackage{xeCJK,fontspec,ruby} 
\usepackage{mathrsfs}
\usepackage{amsfonts}
\usepackage{cancel,soul}  
\usepackage{amssymb}
\usepackage{amsthm} 
\usepackage{enumerate}
\usepackage{amsmath}
\usepackage{array}
\usepackage{framed}
\usepackage{bm}
\usepackage{pgfplots}
\usepackage{graphicx}
\usepackage{hyperref}
\usepackage{color}

= 0pt \leftmargin     = 1.25in \topmargin =0pt \headheight     = 0pt \headsep
= 0pt \topskip =0pt
\def\sqr#1#2{{\vcenter{\vbox{\hrule height.#2pt
              \hbox{\vrule width.#2pt height#1pt \kern#1pt \vrule width.#2pt}
              \hrule height.#2pt}}}}

\def\3n{\negthinspace \negthinspace \negthinspace }
\def\2n{\negthinspace \negthinspace }
\def\1n{\negthinspace }

\def\={\buildrel \triangle \over =}

\def\no{\noindent}

\def\bs{\bigskip}

\newtheorem{assumption}{Assumption}[section]
\newtheorem{lemma}{Lemma}[section]
\newtheorem{remark}{Remark}[section]

\newtheorem{theorem}{Theorem}[section]

\newtheorem{definition}{Definition}[section]

\newtheorem{proposition}{Proposition}[section]

\makeatletter
   
   \@addtoreset{equation}{section}
\makeatother
\begin{document}
	\title{\bf  Fuzzy matrix analysis in Gaussian PDMF space with applications to fuzzy AHP 
	}
	\author{Chuang Zheng\thanks{ School of Mathematical Sciences,
			Beijing Normal University,
			100875 Beijing,
			China.   Email: chuang.zheng@bnu.edu.cn.
	}}
	\maketitle 
    \begin{abstract}
		In this paper, we establish the fuzzy matrix algebra with fuzzy elements in the Gaussian PDMF space, such as determinant, spectrum, eigenvalues and eigenvectors.  A Fuzzy Perron--Frobenius-type theorem is established with fuzzy Perron pair and the consistency analysis of fuzzy reciprocal matrices is introduced. We then recover fuzzy weights from a consistent fuzzy matrix and formulate the fuzzy consistency index (FCI) and fuzzy consistency ratio (FCR). Consequently, we propose a new fuzzy AHP method, in which Saaty's nine-level linguistic judgments are represented by fuzzy terms and the priorities are derived through the fuzzy Perron pair without defuzzification. The proposed method provides a unified algebraic framework for fuzzy matrix analysis and fuzzy AHP, where linguistic judgments are directly  processed. It offers an algebraic bridge between linguistic judgments and computable fuzzy models.
    \end{abstract}
  
	\bs

	\no{\bf Key Words}. Fuzzy number; Gaussian probability density membership function (Gaussian PDMF) space; Fuzzy AHP; Fuzzy pairwise comparison matrix; Fuzzy eigenvalue; Fuzzy eigenvector; Fuzzy consistency index; Fuzzy consistency ratio.
\section{Introduction}
Fuzzy set theory, introduced by Zadeh \cite{Zadeh1965}, addresses the representation of imprecise quantities and non-statistical uncertainty. Each fuzzy element, such as a fuzzy number or word, is assigned to a membership function that ranges over $[0,1]$.  If the value of the membership function is $f(x)\in[0,1]$ at some point $x$, it means that the membership degree of $x$  is $f(x)$.  This statement is similar to the probability at $x$ being $f(x)$, but is more ambiguous and easier to understand by engineers. However, the fundamental elements of the set, which turn out to be functions, typically belong to an infinite-dimensional space, posing significant challenges from a mathematical perspective.  For instance, ordering real numbers is trivial, while ranking functions is tremendously difficult: different distance metrics over an infinite-dimensional space lead to incompatible ordering relations. Accordingly, it is difficult to find an objective way to measure the linguistic uncertainty. (cf. \cite{bellman1970decision}). 
Several methodologies have been investigated to deal with the feature of membership functions, such as entropy (\cite{Zadeh1968, DeLuca1972,Kaufmann1975}), similarity (\cite{Chen2003TFS}), ranking methods (\cite{Li2023FSS, Kou2027FSS}), etc. 

On the other hand, Analytic Hierarchy Process (AHP), proposed by Saaty \cite{Saaty1977}, is a widely used multi-criteria decision-making method. It uses pairwise comparisons of alternatives and criteria, typically expressed through linguistic judgments. In classical AHP, these words are mapped to precise numerical values in a reciprocal comparison matrix. 
The eigenvalue method is then used to derive priority vectors and consistency indices. However, it may not adequately reflect decision-makers' judgments. Fuzzy AHP has been developed to incorporate fuzzy numbers into the pairwise comparison matrices, allowing for more flexible and realistic modeling of preferences. 

Most existing fuzzy AHP methods have been developed based on various kinds of fuzzy numbers, including triangular, trapezoidal, intuitionistic, and hesitant fuzzy numbers \cite{Buckley1985FSS,Chang1996EJOR,Wang2006FSS,Bozbura2007ESWA,Xu2007TFS,Xia2011TFS}. Buckley \cite{Buckley1985FSS} first extended the classical AHP to a fuzzy environment by introducing triangular fuzzy numbers for pairwise comparison judgments. Chang \cite{Chang1996EJOR} proposed the well-known extent analysis method, which has become one of the most widely adopted fuzzy AHP techniques. Wang and Elhag \cite{Wang2006FSS} further investigated the normalization of fuzzy weights to improve the theoretical foundation of fuzzy AHP. Bozbura et al. \cite{Bozbura2007ESWA} demonstrated the applicability of fuzzy AHP to human capital evaluation and other practical decision-making problems. Xu \cite{Xu2007TFS} developed aggregation operators for intuitionistic fuzzy information, providing a more expressive framework for handling uncertain preferences. Xia and Xu \cite{Xia2011TFS} further generalized this framework by introducing hesitant fuzzy information aggregation, allowing decision makers to express multiple possible membership values simultaneously. Krej{\v{c}}i  \cite{Krejci2017FSS} proposed a reciprocal-preserving fuzzy eigenvector method for fuzzy pairwise comparison matrices based on the triangular fuzzy number reciprocity. Ram{\'\i}k \cite{Ramik2021FSS} further studied priority derivation from pairwise comparison matrices with fuzzy elements. 
See \cite{Mardani2015ESWA,Liu2020ESWA} for recent comprehensive reviews of fuzzy AHP methods.

Despite these developments, fuzzy AHP methods still face challenges concerning their mathematical foundations, particularly in spectral analysis, reciprocal consistency and practical validity. These issues have been extensively discussed in the literature \cite{Zhu2014EJOR, Fedrizzi2015IJUFKS, Chan2019DSS,Ahmed2024SoftComputing}. 
From an algebraic perspective, Kim and Roush \cite{FSS1980KimK} introduced the algebraic theory of generalized max-min fuzzy matrices, which was further extended by Kim et al. \cite{FSS1989KimJ}. However, these approaches are based on lattice-semiring structures that lack additive inverses and therefore do not support the multiplicative consistency analysis and reciprocal eigenvalue computation required by AHP. Recent work continues studying fuzzy eigenvectors and interval eigenvector tolerances in related algebras  \cite{Matusiewicz2023FSS,Gavalec2021FSS}, while fuzzy matrix equations and dual fuzzy linear systems remain active \cite{He2024FSS,Dragic2024FSS}.
For example, a related difficulty arises in the reciprocity of fuzzy  numbers. Commonly, the reciprocal of a triangular fuzzy number $(a,b,c)$ is defined as $(1/c,1/b,1/a)$. This operation provides a natural extension of scalar reciprocation, but it does not ensure the multiplicative consistency and lacks a rigorous fuzzy matrix analysis. These limitations motivate the development of a mathematically self-consistent fuzzy AHP framework, in which fuzzy reciprocal matrices, spectral theory, and consistency analysis must be established within a unified algebraic structure.

Recently, a new class of fuzzy numbers based on probability density membership functions (PDMFs) was proposed in \cite{MR4598486}, providing a unified parametric representation by integrating probability density functions with perceptual mapping mechanisms. Subsequently, an algebraic framework, including ring and vector space structures, was established in the Gaussian PDMF space \cite{MR4851866}. More recently, Zheng \cite{MR5018340} investigated its fuzzy matrix algebraic structure and applied it to semi-fuzzy and fully fuzzy linear systems. Unlike conventional parametric fuzzy numbers, Gaussian PDMF numbers are capable of characterizing three semantic aspects of fuzzy information, namely the core value, spread width, and shape, within a unified parametric representation and algebraic framework. 

Motivated by this observation, we establish a mathematically self-consistent fuzzy AHP framework based on the fuzzy matrix algebra over the Gaussian PDMF space. Specifically, fuzzy reciprocal matrices are formulated in the Gaussian PDMF space, and a spectral theory is developed by introducing fuzzy eigenvalues and eigenvectors together with several properties. A fuzzy Perron--Frobenius-type theorem is then established, extending the classical PF theory to the Gaussian PDMF fuzzy setting. Furthermore, fuzzy consistency index (FCI) and fuzzy consistency ratio (FCR) are defined to provide a rigorous axiomatic basis for priority weight derivation and consistency evaluation in fuzzy AHP. Finally, a decision procedure is designed to demonstrate the applicability of fuzzy AHP framework over Gaussian PDMF space. 

The rest of this paper is organized as follows.
Section \ref{sec:prelim} introduces the notation and algebraic definitions for Gaussian PDMF numbers and the corresponding fuzzy matrix algebra. 
Section \ref{sec:fuzzy matrix} defines fuzzy eigenvalues and eigenvectors and establishes their properties. For a core-positive fuzzy matrix, a PF-type theorem is proven with fuzzy Perron pair.
Section \ref{sec:PCM} investigates pairwise comparison matrices and establishes the relationship between fuzzy weights and fuzzy eigenvectors. Fuzzy consistency index and fuzzy consistency ratio are formulated.
Section \ref{sec:fuzzy AHP} gives the decision procedure of the fuzzy AHP method and the new algorithm.
Finally, Section \ref{sec:conclusions} concludes the paper. Technical proofs and comparison with other types of fuzzy numbers are collected in the Appendix.

\section{Preliminaries}\label{sec:prelim}
This section gives the basic definitions of Gaussian PDMF fuzzy numbers and fuzzy matrix. The notations and operations will be used throughout the paper.
\subsection{Fuzzy numbers}\label{GPDMF}
We recall the definitions of the Gaussian PDMF fuzzy numbers and their algebraic structures. 
\begin{definition} 
	Let $d^-, d^+>0$, and let $x,\mu^-,\mu^+$ be real numbers. Define a function space $X$ consisting of membership functions of the form 
\begin{equation}\label{abcmumu}
f  (\tau)
=
f(\tau;x,d^-,d^+,\mu^{-},\mu^{+})
\=
\left \{
\begin{aligned}	
&0, &\tau \in (-\infty,x-d^-]\\
&f_{-}(\tau;x,d^-,\mu^{-}),  &\tau\in (x-d^-,x)\\
& 1 , &\tau=x\\
&f_{+}(\tau;x,d^+,\mu^{+}),  &\tau\in (x,x+d^+)\\
&0,    &\tau\in [x+d^+,+\infty)\\
\end{aligned}
\right.
\end{equation}
where 
$$ 
\begin{aligned}
f_{-}(\tau;x,d^-,\mu^{-})
&=\int_{-\infty}^{\tan\left(\frac{\pi}{d^-}(\tau-x+d^-)-\frac{\pi}{2}\right)}\frac{1}{\sqrt{ 2\pi}}e^{-\frac12(t-\mu^{-})^{2}}dt, \qquad \tau\in(x-d^-,x),\\ 
f_{+}(\tau;x,d^+,\mu^{+})
	&=\int_{-\infty}^{\tan\left(\frac{\pi}{d^+}(x+d^+-\tau)-\frac{\pi}{2}\right)}\frac{1}{\sqrt{ 2\pi}}e^{-\frac12(t-\mu^{+})^{2}}dt, \qquad \tau\in(x,x+d^+).
\end{aligned}
$$
A nonlinear function $f(\cdot)$ is called a Gaussian probability density membership function, abbreviated by {\bf { Gaussian PDMF}}, and the corresponding function space is called the {\bf {Gaussian PDMF Space}}.  More precisely,  
\begin{equation*}
	X\=\{f:\mathbb{R} \rightarrow [0,1]  \;\; \hbox{has the form \eqref{abcmumu} 
    }     \}.
\end{equation*} 
\end{definition}

Note that $f(\cdot)$ is nonlinear and satisfies the standard assumptions of fuzzy numbers, including fuzzy convexity, normality, upper semi-continuity, and compact support. The compact support of $f(\cdot)$ is the interval $[x-d^-, x+d^+]$, and the core of $f(\cdot)$ is the singleton $\{x\}$ where the membership degree is equal to $1$.

Consequently, under the nonlinear function pair $(\tan, G)$\footnote{See other choices of nonlinear functions in \cite{Wang2022CCC}.}, each fuzzy number centered approximately at $x$ is uniquely determined by five parameters $ x, d^-, d^+, \mu^-, \mu^+.$
For convenience, we shall use the notation 
\begin{equation}\label{def:tx}
\tilde x =\langle x; d^-_{x}, d^+_{x},\mu^-_{x},\mu^+_{x}\rangle
\end{equation}
to denote ``approximately $x$" in Gaussian PDMF space. This expression remains if $x$ is replaced by other symbols.

 Among these parameters, $x\in \mathbb{R}$ represents the {\bf core value} of the fuzzy number $\tilde{x}$, namely the unique point with membership degree equal to $1$. The {\bf spread} parameters $d^-_{x}$ and $d^+_{x}$ describe the left and right lengths of the compact support, respectively, and characterize the fuzziness of $\tilde{x}$. The {\bf shape} parameters $\mu^-_{x}$ and $\mu^+_{x}$ determine the left and right profiles of the membership function, respectively, and characterize the  shape of $\tilde{x}$, in the sense that larger absolute values of $\mu^-_{x}$ and $\mu^+_{x}$ correspond to a clearer (less ambiguous) fuzzy number.
 \footnote{$\mu^-_{x}$ and $\mu^+_{x}$ are uniquely determined by two control points $P(x^{-}, y^{-}), Q(x^{+}, y^{+})$. The commonly used triangular fuzzy number is a special case: the control point $P$ resides on the line segment between $(x-d_x^-,0)$ and $(x,1)$ and $Q$ resides on the line segment between $(x,1)$ and $(x+d_x^+,0)$. See Theorem $4.1$ of \cite{MR4598486} for the detailed  description of the relationship between point $P$ (resp. $Q$) and $\mu^-$ (resp. $\mu^+$).} 

The definitions of the addition, multiplication, subtraction and  scalar multiplication on $\mathbb{R}$ are given on the Gaussian PDMF space $X $ in \cite{MR4598486} and upgraded later in (\cite{MR5018340}). We slightly change the definitions as follows:
\begin{definition} \label{def:operation}
Let $\tilde{x}_{1}, \tilde{x}_{2}$ be two Gaussian PDMFs in $X$. Fix $\alpha>0, \alpha\neq 1$, we define
\begin{enumerate}[(1)]
    \item
    $\tilde{x}_{1}+\tilde{x}_{2}
    =\langle x_1+x_2;\,
    d^-_{x_1}d^-_{x_2},\,
    d^+_{x_1}d^+_{x_2},\,
    \mu^{-}_{x_1}+\mu^{-}_{x_2},\,
    \mu^{+}_{x_1}+\mu^{+}_{x_2} \rangle$,
    \item
    $\lambda \tilde{x}
    =\langle \lambda x;\,
    (d^-_{x})^\lambda,\,
    (d^+_{x})^\lambda,\,
    \lambda \mu^{-}_{x},\,
    \lambda\mu^{+}_{x} \rangle$,
    \item
    $\tilde{x}_{1}-\tilde{x}_{2}
    =\langle x_{1}-x_{2};\,
    d^-_{x_1} (d^-_{x_2})^{-1},\,
    d^+_{x_1}(d^+_{x_2})^{-1},\,
    \mu^{-}_{x_1}-\mu^{-}_{x_2},\,
    \mu^{+}_{x_1}-\mu^{+}_{x_2} \rangle$,
    \item
    $\tilde{x}_{1}\times\tilde{x}_{2}
    =\langle x_{1}x_{2};\,
    (d^-_{x_1})^{\log_{\alpha} d^-_{x_2}},\,
    (d^+_{x_1})^{\log_{\alpha} d^+_{x_2}},\,
    \mu^{-}_{x_1}\mu^{-}_{x_2},\,
    \mu^{+}_{x_1}\mu^{+}_{x_2} \rangle$.
\end{enumerate}
We say $\tilde{x}_1=\tilde{x}_2$ if all five elements are identical, i.e.,
$x_1=x_2$, $d^-_{x_1}=d^-_{x_2}$, $d^+_{x_1}=d^+_{x_2}$,
$\mu^{-}_{x_1}=\mu^{-}_{x_2}$ and $\mu^{+}_{x_1}=\mu^{+}_{x_2}$.
\end{definition}

\begin{remark}
    Note that in Definition \ref{def:operation}, the multiplication is defined with arbitrary base $\alpha$ instead of the natural base $e$ in \cite{MR5018340}. The parameter $\alpha$ plays a scaling role in the multiplication of Gaussian PDMF fuzzy numbers. Specifically, the resulting left and right widths are determined by
$$
d_{xy}^{\pm}=(d_x^{\pm})^{\log_\alpha d_y^{\pm}}
=\left((d_x^{\pm})^{\ln d_y^{\pm}}\right)^{\frac{1}{\ln\alpha}}.
$$
Hence, the choice of $\alpha$ affects the scaling of the width parameters and thereby provides a mechanism for adjusting the spread of the resulting Gaussian PDMF fuzzy number. This parameter-dependent scaling provides additional flexibility in controlling the supports of the resulting fuzzy numbers. Especially, for fuzzy AHP procedure, it provides the positivity of the linguistic values. See Proposition \ref{pro:positivityFN} for more details. It is crucial to adjust the theoretical fuzzy matrix theory to the fuzzy AHP procedure to avoid ``contradiction paradox", as indicated by \cite{Zhu1999EJOR}.
\end{remark}

Under the above operations, $(X, +)$ is also an abelian group with the identity element $\tilde{0}=\langle0;1,1,0,0\rangle$, and $(X, +, \times)$ is a ring with identity $\tilde{1}=\langle1;\alpha,\alpha,1,1\rangle$.
For $x\neq 0, d^-_{x}\neq 1, d^+_{x}\neq 1,\mu^-_{x}\neq0$ and $\mu^+_{x}\neq0$, the inverse of $\tilde{x}$ exists and is uniquely given by
   \begin{equation}\label{inverse:x}
    \tilde{x}^{-1}=\langle \frac{1}{x};\alpha^{\frac{1}{\log_{\alpha} d^-_{x}}},\alpha^{\frac{1}{\log_{\alpha} d^+_{x}}},\frac{1}{\mu^-_{x}},\frac{1}{\mu^+_{x}}\rangle.
   \end{equation}
Note that the new multiplication definition (compared to the one in \cite{MR5018340}) introduces a scaling factor of $(\ln\alpha)^2$ to the original inverse factor 
$$
d^\pm_{x^{-1}} = \big(e^{\ln\alpha}\big)^{\frac{\ln\alpha}{\ln d_x^\pm}}
= \left[\exp\left(\frac{1}{\ln d_x^\pm}\right)\right]^{(\ln\alpha)^2}.
$$
When $\alpha<e$, it reduces the width and when  $\alpha>e$, it increases the resulting width of the compact support of the fuzzy number.

\subsection{Fuzzy matrix}

An array of elements of the form
$$
\begin{pmatrix}
  \tilde{a}_{11} & \tilde{a}_{12} & \tilde{a}_{13} & \cdots & \tilde{a}_{1n} \\
\tilde{a}_{21} & \tilde{a}_{22} & \tilde{a}_{23} & \cdots & \tilde{a}_{2n} \\
\vdots & \vdots & \vdots & & \vdots \\
\tilde{a}_{m1} & \tilde{a}_{m2} & \tilde{a}_{m3} & \cdots & \tilde{a}_{mn}
\end{pmatrix}
$$
with $\tilde{a}_{ij}\in X$, $m$ rows (horizontal), and $n$ columns (vertical), is called an {\bf{$\bm{m\times n}$ fuzzy matrix} }over $X$. An $n\times n$ fuzzy matrix is called a {\bf{square fuzzy matrix}} and is denoted by $\bm{\tilde{A}}$.
An $n\times n$ matrix with $\tilde{a}_{ij} = \tilde{0}=\langle0;1,1,0,0\rangle$ for all $i\neq j$ is called a {\bf diagonal fuzzy matrix}. 
The {\bf identity fuzzy matrix }$\bm{\tilde{I}}_n$ is the $n\times n$ diagonal fuzzy matrix with $\tilde{1}=\langle1;\alpha,\alpha,1,1\rangle$ in each entry on the main diagonal; that is, $\bm{\tilde{I}}_n=(\tilde{1}\delta_{ij})$ where $\delta$ is the Kronecker delta. The $m\times n$ fuzzy matrices with all entries $\tilde{0}$ are called {\bf zero fuzzy matrices}. 
If $\bm{\tilde{A}}=(\tilde{a}_{ij})$ is an $m\times n$ fuzzy matrix and $\bm{\tilde{B}}=(\tilde{b}_{ij})$ is an $n\times p$ matrix then the {\bf product }$\bm{\tilde{A}}\bm{\tilde{B}}$ is defined to be the $m\times p$ matrix $(\tilde{c}_{ij})$ where $\displaystyle\tilde{c}_{ij}=\sum_{k = 1}^{n}\tilde{a}_{ik}\tilde{b}_{kj}$. 
If $A=({a}_{ij})$ is an $m\times n$ crisp matrix and $\bm{\tilde{B}}=(\tilde{b}_{ij})$ is an $n\times p$ fuzzy matrix then the {\bf scalar product }$A\bm{\tilde{B}}$ is defined to be the $m\times p$ matrix $(\tilde{c}_{ij})$ where $\displaystyle\tilde{c}_{ij}=\sum_{k = 1}^{n}{a}_{ik}\tilde{b}_{kj}$.  If $\bm{A}=(\tilde{a}_{ij})$ is an $m\times n$ fuzzy matrix and $\tilde{r}\in X$, $\tilde{r}\bm{\tilde{A}}$ is the $m\times n$ fuzzy matrix $(\tilde{r}\tilde{a}_{ij})$ and $ \bm{\tilde{A}}\tilde{r}$ is the $m\times n$ fuzzy matrix $(\tilde{a}_{ij}\tilde{r})$; $\tilde{r}\tilde{I}_n$ is called a {\bf scalar fuzzy matrix}.

The multiplication between a fuzzy matrix $\bm{\tilde{A}} $ and a fuzzy number vector $ \bm{\tilde{x}}$  is:
\begin{definition}\label{def:explicit_eigenvalue2}
    Let $\tilde{\boldsymbol{A}}=(\tilde{a}_{ik})$ be an $m\times n$ Gaussian PDMF fuzzy matrix, and $\tilde{\bm{x}}=\left(\tilde{x}_1,\tilde{x}_2,\dots,\tilde{x}_n\right)^T\in X^n$ be an $n$-dimensional fuzzy vector. The product $\tilde{\boldsymbol{A}}\tilde{\bm{x}}$ is defined as an $m$-dimensional fuzzy number vector $\tilde{\boldsymbol{b}}=\left(\tilde{b}_1,\tilde{b}_2,\dots,\tilde{b}_m\right)^T\in X^m$, where
$$
\tilde{b}_i = \sum_{k=1}^n \tilde{a}_{ik} \tilde{x}_k,\quad i=1,2,\dots,m.
$$
\end{definition}
\begin{remark}
Note that the explicit five-parameter form of each fuzzy component $\tilde{b}_i (i=1,2,\dots,m)$ is slightly different to the definitions in \cite{MR5018340} with the formula
$$
\tilde{b}_i = \left\langle \sum_{k=1}^n a_{ik}x_k;\ \prod_{k=1}^n \left(d_{a_{ik}}^-\right)^{\log_{\alpha}d^-_{x_k}},\ \prod_{k=1}^n \left(d_{a_{ik}}^+\right)^{\log_{\alpha}d^+_{x_k}},\ \sum_{k=1}^n \mu_{a_{ik}}^-\mu_{x_k}^-,\ \sum_{k=1}^n \mu_{a_{ik}}^+\mu_{x_k}^+ \right\rangle.
$$
\end{remark}
Since a fuzzy number in $X$ can be represented by a five-tuple, the following notation is natural.
\begin{definition}\label{def:5matrices} An $n\times n$ Gaussian PDMF matrix $\tilde{\bm{A}}$ is denoted by
$$
\tilde{\bm{A}}
\=
\langle{A}; {D}^-_A, {D}^+_A, {M}^-_A, {M}^+_A\rangle,
$$
with five parameter matrices
$$
{A} = (a_{ij}), \quad  {D}^-_A = (d_{a_{ij}}^-), \quad {D}^+_A = (d_{a_{ij}}^+),
\quad
{M}^-_A =  (\mu_{a_{ij}}^-), \quad {M}^+_A = (\mu_{a_{ij}}^+).
$$
We call $A$ the {\bf{core matrix}} of $\tilde{\bm{A}}$.
\end{definition}
The following notation will be used for facilitating the proof in Section \ref{sec:fuzzy matrix}. 
\begin{definition}\label{def:logmatrices}
For a Gaussian PDMF fuzzy matrix $\tilde{\bm A}=\langle A;D_A^-,D_A^+,M_A^-,M_A^+\rangle$ we write
$$
\log_{\alpha}D_A^-
=
\bigl(\log_{\alpha}d_{ij}^-\bigr)_{n\times n},
\qquad
\log_{\alpha}D_A^+
=
\bigl(\log_{\alpha}d_{ij}^+\bigr)_{n\times n}.
$$
The same notation is used for an arbitrary fuzzy matrix $\tilde{\bm B}$. For a real square matrix $B$, $\sigma(B)$ denotes its spectrum and $\rho(B)=\max\{|\lambda|:\lambda\in\sigma(B)\}$ its spectral radius.
\end{definition}

\section{Fuzzy matrix analysis}\label{sec:fuzzy matrix}
In this section, we take the first step toward the spectral theory of fuzzy matrices over $X$. 
In the first part  we define the fuzzy determinant, fuzzy characteristic equation, fuzzy characteristic roots, fuzzy eigenvalues and eigenvectors. The relation between fuzzy characteristic roots and fuzzy eigenvalues is discussed. 
In the second part we prove a  Perron--Frobenius-type  theorem for fuzzy matrices under suitable assumptions.

\subsection{Fuzzy eigenvalues and eigenvectors}
Since $X$ is a commutative ring with identity $\tilde{1}=\langle1,\alpha,\alpha,1,1\rangle$, we are ready to define the fuzzy eigenvalue and fuzzy eigenvector of a fuzzy matrix $\tilde{\bm{A}}$ over $X$. The following definitions are standard formal definitions for rings.  
\begin{definition}\label{def:eigenvalue2}
Let $\bm{\tilde{A}}$ be an $n \times n$ fuzzy matrix over $X$. If there exists a nonzero $n$-dimensional fuzzy vector $\bm{\tilde{x}} \neq \bm{\tilde{0}}$ and a fuzzy number $ \tilde{\lambda}$ such that
\begin{equation}\label{eq:eigenvalue2}
    \bm{\tilde{A}} \, \tilde{\bm{x}} = \tilde{\lambda} \,\tilde{\bm{x}},
\end{equation}
then $\tilde{\lambda}$ is called a {\bf{fuzzy eigenvalue}} of the fuzzy matrix $\bm{\tilde{A}}$, and $\tilde{\bm{x}}$ is called a corresponding {\bf{fuzzy eigenvector}}  associated with $\tilde{\lambda}$.
\end{definition}
\begin{definition} 
Let $\bm{\tilde{A}}=(\tilde{a}_{ij})$ be an $n\times n$ fuzzy matrix over $X$. The {\bf determinant} of $\bm{\tilde{A}}$ is defined by
$$
\det(\bm{\tilde{A}}) = \sum_{\sigma\in S_n} \operatorname{sgn}(\sigma) \prod_{i=1}^{n} \tilde{a}_{i\sigma(i)},
$$
where $S_n$ is the symmetric group of all permutations of $\{1,2,\dots,n\}$ and $\operatorname{sgn}(\sigma)$ denotes the sign of the permutation $\sigma$.
\end{definition}
Consequently, the characteristic  polynomial of $\bm{\tilde{A}}$ is defined by
\begin{definition}
Let $\bm{\tilde{A}}$ be an $n\times n$ fuzzy matrix and let $\bm{\tilde{I}}_n$ denote the identity fuzzy matrix. The equation
\begin{equation}\label{eq:fuzzy_cha}
\det\!\left( \bm{\tilde{A}} - \tilde{\lambda}\bm{\tilde{I}}_n \right) = \tilde{0}
\end{equation}
is called the {\bf fuzzy characteristic equation} of $\bm{\tilde{A}}$. Any fuzzy number $ \tilde{\lambda} 
$  satisfying \eqref{eq:fuzzy_cha} is called a {\bf fuzzy characteristic root} of the fuzzy matrix $\bm{\tilde{A}}$.
\end{definition}

The relation between the characteristic roots and eigenvalues of $\bm{\tilde{A}}$ is as follows.
\begin{theorem}\label{root2value}
Let $\bm{\tilde{A}}\in X^{n\times n}$ and $\tilde{\lambda}\in X$. If $\tilde{\lambda}$ is a fuzzy characteristic root of $\bm{\tilde{A}}$, then $\tilde{\lambda}$ is a fuzzy eigenvalue of $\bm{\tilde{A}}$.
\end{theorem}
 
\begin{remark}
    The above result clarifies the precise relationship between fuzzy characteristic roots and fuzzy eigenvalues over $X$. Since $X$ is a commutative ring rather than a field, the equivalence between the vanishing of $\det \;\! (\bm{\tilde{A}} - \tilde{\lambda}\bm{\tilde{I}}_n )$ and the existence of a nonzero fuzzy vector satisfying  $  \bm{\tilde{A}} \, \tilde{\bm{x}} = \tilde{\lambda} \,\tilde{\bm{x}}$  cannot be taken for granted in both directions as in linear algebra over $\mathbb{R}$. In fact, the converse implication of the result does not hold, and a counterexample can be constructed via the zero divisor. We leave the details to the reader.
\end{remark}
\begin{proof}[Proof of Theorem \ref{root2value}]
Let the Gaussian PDMF matrix $\tilde{\bm{A}}=\langle A;D_A^-,D_A^+,M_A^-,M_A^+\rangle$ and $\tilde{\lambda}=\langle\lambda;d_\lambda^-,d_\lambda^+,\mu_\lambda^-,\mu_\lambda^+\rangle$.
Define
$$
\tilde{\bm{B}}=\tilde{\bm{A}}-\tilde{\lambda}\tilde{\bm{I}}_n.
$$
By the arithmetic rule of Gaussian PDMF matrices and Definition \ref{def:5matrices}, $\tilde{\bm{B}}$ has the form
$$
\tilde{\bm{B}}=\langle B; D_B^-,D_B^+,M_B^-,M_B^+\rangle
$$
with five real matrices
$$
B     = A-\lambda I_n,\;
M_B^- = M_A^--\mu_\lambda^-I_n,\;
M_B^+ = M_A^+-\mu_\lambda^+I_n,
$$
$$
D_B^- =
\begin{pmatrix}
  \frac{d_{a_{11}}^-}{d_\lambda^-} & d_{a_{12}}^- & d_{a_{13}}^- & \cdots & d_{a_{1n}}^- \\
  d_{a_{21}}^- & \frac{d_{a_{22}}^-}{d_\lambda^-} & d_{a_{23}}^- & \cdots & d_{a_{2n}}^- \\
\vdots & \vdots & \vdots & & \vdots \\
d_{a_{n1}}^- & d_{a_{n2}}^- & d_{a_{n3}}^- & \cdots & \frac{d_{a_{nn}}^-}{d_\lambda^-}
\end{pmatrix},
\;
D_B^+ =
\begin{pmatrix}
\frac{d_{a_{11}}^+}{d_\lambda^+} & d_{a_{12}}^+ & d_{a_{13}}^+ & \cdots & d_{a_{1n}}^+ \\
  d_{a_{21}}^+ & \frac{d_{a_{22}}^+}{d_\lambda^+} & d_{a_{23}}^+ & \cdots & d_{a_{2n}}^+ \\
\vdots & \vdots & \vdots & & \vdots \\
d_{a_{n1}}^+ & d_{a_{n2}}^+ & d_{a_{n3}}^+ & \cdots & \frac{d_{a_{nn}}^+}{d_\lambda^+}
\end{pmatrix}.
$$
The condition $\det(\tilde{\bm{B}})=\tilde{0}$ is equivalent to
$$
\det(B) = 0, 
\;
\det(\log_\alpha D_B^-)=0, \; \det(\log_\alpha D_B^+)=0,        
\;
\det(M_B^-)=0, \; \det(M_B^+)=0,
$$
for $\alpha>0$ and $\alpha\neq1$.  Consequently, all five real matrices
$B$, $\log_\alpha D_B^-$, $\log_\alpha D_B^+$, $M_B^-$, and $M_B^+$
are singular. Hence, there exist nonzero real vectors
$$
\bm{x}\in\ker(B),\quad
\bm{l}_x^-\in\ker(L_B^-),\quad
\bm{l}_x^+\in\ker(L_B^+),\quad
\bm{\mu}_x^-\in\ker(M_B^-),\quad
\bm{\mu}_x^+\in\ker(M_B^+),
$$
satisfying
$$ 
B\bm{x} =\bm{0}, \quad
L_B^-\bm{l}_x^- =\bm{0}, \quad
L_B^+\bm{l}_x^+ =\bm{0}, \quad
M_B^-\bm{\mu}_x^- =\bm{0}, \quad
M_B^+\bm{\mu}_x^+ =\bm{0}.
$$
Now, define the Gaussian PDMF fuzzy vector
$$
\tilde{\bm{x}}
=
\langle
\bm{x}; \bm{d}_x^-, \bm{d}_x^+, \bm{\mu}_x^-, \bm{\mu}_x^+ \rangle,
$$
where
$
\bm{d}_x^-=\alpha^{\bm{l}_x^-},
\bm{d}_x^+=\alpha^{\bm{l}_x^+}
$
with the exponentiation understood componentwise.
Since $\alpha>0$, all components of
$\bm{d}_x^-$ and $\bm{d}_x^+$ are strictly positive.
Moreover, $\bm{x}\neq\bm{0}$, so
$\tilde{\bm{x}}\neq\tilde{\bm{0}}$.

By the five-matrix representation of Gaussian PDMF
fuzzy matrix-vector multiplication, we obtain
$$
(\tilde{\bm{A}}-\tilde{\lambda}\tilde{\bm{I}}_n)
\tilde{\bm{x}}
=
\tilde{\bm{B}}\tilde{\bm{x}}
=
\left\langle
B\bm{x};
\alpha^{L_B^-\bm{l}_x^-},
\alpha^{L_B^+\bm{l}_x^+},
M_B^-\bm{\mu}_x^-,
M_B^+\bm{\mu}_x^+
\right\rangle
=
\left\langle
0; \alpha^{0}, \alpha^{0}, 0, 0 \right\rangle
=\tilde{0},
$$
which implies
$$
\tilde{\bm{A}}\tilde{\bm{x}}
=
\tilde{\lambda}\tilde{\bm{x}}.
$$
Since $\tilde{\bm{x}}\neq\tilde{\bm{0}}$,
$\tilde{\lambda}$ is a fuzzy eigenvalue of
$\tilde{\bm{A}}$. This completes the proof.
\end{proof}

\subsection{Priority eigenvectors: fuzzy PF-type theorem}\label{PF_theory}
We first give  some necessary definitions and lemmas, then state the main result in Theorem \ref{main2} with the priority vector of the fuzzy matrix.

\begin{definition} $\tilde{\bm A}$ is called {\bf core-irreducible} if its core matrix $A$ is irreducible, namely, there does not exist a permutation matrix
$P$ such that 
$$
P^{-1}A P =\begin{pmatrix}
B&C\\
0&D
\end{pmatrix}.
$$
\end{definition}

\begin{definition} Let  $ \tilde{\bm{x}} = (\tilde{x}_1,\ldots,\tilde{x}_n)^T \in X^n$. The fuzzy vector $\tilde{\bm{x}}$ is called {\bf core-positive} if its core-value vector $ {\bm{x}}=(x_1,\ldots,x_n)^T $ satisfies
\[
x_i>0,\qquad i=1,\ldots,n .
\]
\end{definition}
The following concept is needed for a real square matrix $B$ with spectrum $\sigma(B)$.
\begin{definition}\label{lambda_max}
For a real square matrix $B$ let 
$$
\theta(B)=\max\{\operatorname{Re}\lambda:\lambda\in\sigma(B)\}
$$
be its {\bf spectral abscissa}, i.e.\ the largest real part in the spectrum; if $\theta(B)\in\sigma(B)$, we call $\theta(B)$ the {\bf dominant real eigenvalue} of $B$ and write $\lambda_{\max}(B)=\theta(B)$. 
\end{definition}

In what follows, the matrices $A, D_A^-, D_A^+, M_A^-,M_A^+$ are those introduced in Definition \ref{def:5matrices}. 
\begin{assumption}\label{assump:bmA}
The core matrix $A$ is nonnegative and irreducible.
Each of the real matrices $\log_\alpha D_A^-$, $\log_\alpha D_A^+$, $M_A^-$, and $M_A^+$ has a unique dominant real eigenvalue in the sense of  Definition~\ref{lambda_max}.
\end{assumption}

Under Assumption \ref{assump:bmA}, the non-core components of Gaussian PDMF satisfy:
\begin{lemma}\label{lem:noncore_spectral}
Let $\tilde{\bm{A}}\in X^{n\times n}$ satisfy Assumption~\ref{assump:bmA}. Denote by
$$
\bm{l}_x^-=\log_\alpha\bm{d}_x^-, \qquad \bm{l}_x^+=\log_\alpha\bm{d}_x^+.
$$
Let $\rho$ be the largest eigenvalue of the core matrix $A$, and let $\theta_{d^-}$, $\theta_{d^+}$, $\theta_{\mu^-}$, and 
$\theta_{\mu^+}$  be the unique real eigenvalues with the largest real parts of $L_A^-$, $L_A^+$,
$M_A^-$, and $M_A^+$, respectively.
Then 
$$
\tilde{\rho}=\langle \rho;d_\rho^-,d_\rho^+,\mu_\rho^-,\mu_\rho^+\rangle
$$
is a fuzzy eigenvalue of $\tilde{\bm{A}}$, where 
$$
d_\rho^-=\alpha^{\theta_{d^-}},\quad d_\rho^+=\alpha^{\theta_{d^+}},\quad
\mu_\rho^-=\theta_{\mu^-},\quad \mu_\rho^+=\theta_{\mu^+}.
$$
Moreover, a corresponding eigenvector $\tilde{\bm{x}}_{\rho}=\langle\bm{x};\bm{d}_{x}^-,\bm{d}_{x}^+,\bm{\mu}_{x}^-,\bm{\mu}_{x}^+\rangle$ belongs to $X^n$ and satisfies
$$
L_A^-\bm{l}_x^-=\theta_{d^-}\bm{l}_x^-,\quad
L_A^+\bm{l}_x^+=\theta_{d^+}\bm{l}_x^+,\quad
M_A^-\bm{\mu}_x^-=\theta_{\mu^-}\bm{\mu}_x^-,\quad
M_A^+\bm{\mu}_x^+=\theta_{\mu^+}\bm{\mu}_x^+.
$$
All above equations are understood as standard real matrix-vector products.
\end{lemma}

\begin{proof}
By Assumption~\ref{assump:bmA}, $\rho$ is an eigenvalue of the
nonnegative core matrix $A$ with a positive eigenvector
$\bm{x}>\bm{0}$. Thus,
$$
A\bm{x}=\rho\bm{x},\quad
L_A^-\bm{l}_x^-=\theta_{d^-}\bm{l}_x^-,\quad
L_A^+\bm{l}_x^+=\theta_{d^+}\bm{l}_x^+,\quad
M_A^-\bm{\mu}_x^-=\theta_{\mu^-}\bm{\mu}_x^-,\quad
M_A^+\bm{\mu}_x^+=\theta_{\mu^+}\bm{\mu}_x^+.
$$
Define
$$
d_\rho^-=\alpha^{\theta_{d^-}},\quad d_\rho^+=\alpha^{\theta_{d^+}},\quad
\mu_\rho^-=\theta_{\mu^-},\quad \mu_\rho^+=\theta_{\mu^+},
$$
and let $\bm{d}_x^\pm=\alpha^{\bm{l}_x^\pm}$,
$$
\tilde{\bm{x}}_\rho=
\langle\bm{x};\bm{d}_x^-,\bm{d}_x^+,\bm{\mu}_x^-,\bm{\mu}_x^+\rangle.
$$
For the core component, $A\bm{x}=\rho\bm{x}$ gives
$$
\sum_{k=1}^n a_{ik}x_k=\rho x_i,\qquad i=1,\ldots,n.
$$
The eigenvalue equations for $L_A^-$ and $L_A^+$ give
$$
\sum_{k=1}^n(\log_{\alpha} d_{a_{ik}}^-)l_{x_k}^-
=\theta_{d^-}l_{x_i}^-,
\qquad
\sum_{k=1}^n(\log_{\alpha} d_{a_{ik}}^+)l_{x_k}^+
=\theta_{d^+}l_{x_i}^+,
\qquad i=1,\ldots,n.
$$
Substituting
$l_{x_k}^-=\log_\alpha d_{x_k}^-$,
$l_{x_k}^+=\log_\alpha d_{x_k}^+$,
$\theta_{d^-}=\log_\alpha d_\rho^-$, and
$\theta_{d^+}=\log_\alpha d_\rho^+$, we obtain
$$
\sum_{k=1}^n
(\log_{\alpha}d_{a_{ik}}^-)
(\log_{\alpha}d_{x_k}^-)
=
(\log_{\alpha}d_\rho^-)
(\log_{\alpha}d_{x_i}^-),
\;
\sum_{k=1}^n
(\log_{\alpha}d_{a_{ik}}^+)
(\log_{\alpha}d_{x_k}^+)
=
(\log_{\alpha}d_\rho^+)
(\log_{\alpha}d_{x_i}^+).
$$
By the logarithmic identity
$\log_\alpha(u^v)=v\log_\alpha u$, these equations are equivalent to
$$
\prod_{k=1}^n(d_{a_{ik}}^-)^{\log_{\alpha}d_{x_k}^-}
=(d_\rho^-)^{\log_{\alpha}d_{x_i}^-},
\qquad
\prod_{k=1}^n(d_{a_{ik}}^+)^{\log_{\alpha}d_{x_k}^+}
=(d_\rho^+)^{\log_{\alpha}d_{x_i}^+}.
$$

Similarly, for the $\mu^-$ and $\mu^+$ components, the corresponding eigenvalue equations directly give
$$
\sum_{k=1}^n\mu_{a_{ik}}^-\mu_{x_k}^-=\mu_\rho^-\mu_{x_i}^-,
\qquad
\sum_{k=1}^n\mu_{a_{ik}}^+\mu_{x_k}^+=\mu_\rho^+\mu_{x_i}^+.
$$
Therefore, by Definition~\ref{def:explicit_eigenvalue2} and the
componentwise equality of Gaussian PDMFs, we have
$$
\tilde{\bm{A}}\tilde{\bm{x}}_\rho
=\tilde{\rho}\tilde{\bm{x}}_\rho,
$$
where
$$
\tilde{\rho}
=
\langle\rho;d_\rho^-,d_\rho^+,
\mu_\rho^-,\mu_\rho^+\rangle,\quad 
\tilde{\bm{x}}_\rho
=
\begin{pmatrix}
\tilde{x}_{\rho,1}\\
\vdots\\
\tilde{x}_{\rho,n}
\end{pmatrix}
=
\begin{pmatrix}
\langle x_1;\alpha^{l_{x_1}^-},\alpha^{l_{x_1}^+},
\mu_{x_1}^-,\mu_{x_1}^+\rangle\\
\vdots\\
\langle x_n;\alpha^{l_{x_n}^-},\alpha^{l_{x_n}^+},
\mu_{x_n}^-,\mu_{x_n}^+\rangle
\end{pmatrix}
\neq\tilde{\bm{0}}.
$$
Hence, $\tilde{\rho}$ is a Gaussian PDMF fuzzy eigenvalue of
$\tilde{\bm{A}}$, with the corresponding nonzero fuzzy eigenvector
$\tilde{\bm{x}}_\rho$.
\end{proof}

Here is a Perron--Frobenius-type theorem for Gaussian PDMF fuzzy matrices.
\begin{theorem}\label{main2}
Let $\tilde{\bm{A}}\in X^{n\times n}$ satisfy Assumption~\ref{assump:bmA}.
Then $\tilde{\bm{A}}$ admits a unique Gaussian PDMF fuzzy
eigenvalue, called the {\bf fuzzy Perron root} of $\tilde{\bm{A}}$ and written
$$
\tilde{\rho}=\rho(\tilde{\bm{A}})
=
\langle \rho(A); \alpha^{\lambda_{\max}(\log_{\alpha} D_A^-)}, \alpha^{\lambda_{\max}(\log_{\alpha} D_A^+)},\lambda_{\max}(M_A^-),\lambda_{\max}(M_A^+) \rangle,
$$
where $A, D_A^-, D_A^+, M_A^-$ and $M_A^+$ are five parameter matrices of $\tilde{\bm{A}}$. Moreover, $\tilde{\rho}$ has a corresponding core-positive fuzzy eigenvector $\tilde{\bm{x}}\in X^n$ such that
$$
\tilde{\bm{A}}\tilde{\bm{x}} = \tilde{\rho}\tilde{\bm{x}}. 
$$
\end{theorem}
Some remarks are in order.
\begin{remark}
The above theorem extends the classical Perron--Frobenius theorem to Gaussian PDMF fuzzy matrices. In the classical setting, the PF theorem guarantees that the spectral radius of a nonnegative irreducible matrix is a positive, real eigenvalue associated with a strictly positive eigenvector. In the Gaussian PDMF setting, the core matrix retains this classical PF property, while the four additional components of the fuzzy
eigenvalue are determined by the corresponding real component matrices. 
\end{remark}
\begin{remark}
Assumption~\ref{assump:bmA} provides sufficient conditions for the existence of a uniquely determined fuzzy eigenvalue and a corresponding core-positive fuzzy eigenvector. 
The uniqueness is componentwise: the core value is the unique Perron eigenvalue of the irreducible nonnegative core matrix $A$, while the four non-core components are determined by the unique dominant real eigenvalues.
This result establishes an algebraic approach to fuzzy priority estimation within the Gaussian PDMF space, without requiring additional optimization procedures or defuzzification during the eigenvalue-based computation. Nevertheless, obtaining fuzzy priorities and ranking them are distinct tasks. The latter requires an appropriate ordering or comparison mechanism for fuzzy numbers, which is beyond the scope of the present work.
\end{remark}

\begin{remark}
Fuzzy Perron root $\rho(\tilde{\bm{A}})$ stays in Gaussian PDMF space since the strict positivity of the width parameters $d^\pm$ is automatically guaranteed by the logarithmic--exponential correspondence. More precisely, the logarithmic transformation maps positive widths $d^\pm$ to real numbers $l^\pm=\log_\alpha d^\pm$, while the inverse exponential transformation maps arbitrary real eigenvector components $l^\pm$ back to strictly positive widths $d^\pm=\alpha^{l^\pm}$. Consequently, the constructed fuzzy eigenvalue and fuzzy eigenvector automatically satisfy the strict positivity requirements for their spread parameters.
\end{remark}

\begin{proof}[Proof of Theorem~\ref{main2}]
Since $\tilde{\bm{A}}$ is core-irreducible and $A\geq\bm{0}$, the core matrix $A$ is an irreducible nonnegative matrix. By the classical Perron--Frobenius theorem, $\rho(A)>0$ is an algebraically simple eigenvalue of $A$ with a strictly positive eigenvector $\bm{x}>\bm{0}$ satisfying 
\begin{equation}\label{eq:PF_core}
A\bm{x}=\rho(A)\bm{x}.
\end{equation}

By Lemma~\ref{lem:noncore_spectral}, the four non-core components can be constructed from the corresponding eigenpairs of $L_A^-$, $L_A^+$, $M_A^-$, and $M_A^+$. Write
$$
\bm{l}_x^-=\log_\alpha\bm{d}_x^-,\qquad
\bm{l}_x^+=\log_\alpha\bm{d}_x^+.
$$
There exist real eigenvectors $\bm{l}_x^-$ and $\bm{l}_x^+$ such that
\begin{equation}\label{eq:PF_dpm}
L_A^-\bm{l}_x^-=\theta_{d^-}\bm{l}_x^-  \qquad \hbox{and}\qquad
L_A^+\bm{l}_x^+=\theta_{d^+}\bm{l}_x^+.
\end{equation}
For the shape parameters, there exist real eigenvectors $\bm{\mu}_x^-$ and $\bm{\mu}_x^+$ satisfying
\begin{equation}\label{eq:PF_pm}
M_A^-\bm{\mu}_x^-=\theta_{\mu^-}\bm{\mu}_x^- \qquad \hbox{and}\qquad 
M_A^+\bm{\mu}_x^+=\theta_{\mu^+}\bm{\mu}_x^+.
\end{equation}
Define
$$
d_\rho^-=\alpha^{\theta_{d^-}},\qquad
d_\rho^+=\alpha^{\theta_{d^+}},\qquad
\mu_\rho^-=\theta_{\mu^-},\qquad
\mu_\rho^+=\theta_{\mu^+},
$$
and set $\bm{d}_x^\pm=\alpha^{\bm{l}_x^\pm}$. Construct
$$
\tilde{\bm{x}}
=
\left\langle
\bm{x};
\bm{d}_x^-,
\bm{d}_x^+,
\bm{\mu}_x^-,
\bm{\mu}_x^+
\right\rangle.
$$
Since $\bm{x}>\bm{0}$ and $\bm{d}_x^\pm>\bm{0}$, every component $\tilde{x}_i$ has a positive core value and positive $d^-$ and $d^+$ components. Because $\mu^\pm\in\mathbb{R}$, it follows that $\tilde{x}_i\in X$ for all $i=1,\ldots,n$. Hence, $\tilde{\bm{x}}\in X^n$ and is core-positive.

For the core component, \eqref{eq:PF_core} gives
$$
\sum_{k=1}^n a_{ik}x_k=\rho x_i,\qquad i=1,\ldots,n.
$$
For the $d^-$ component, since $L_A^-=\log_{\alpha} D_A^-$ and $L_A^+=\log_{\alpha} D_A^+$, \eqref{eq:PF_dpm} give
$$
\sum_{k=1}^n(\log_{\alpha} d_{a_{ik}}^-)l_{x_k}^-
=
\theta_{d^-}l_{x_i}^-, \qquad
\sum_{k=1}^n(\log_{\alpha} d_{a_{ik}}^+)l_{x_k}^+
=
\theta_{d^+}l_{x_i}^+.
$$
Substituting $l_{x_k}^\pm=\log_\alpha d_{x_k}^\pm$ and $\theta_{d^\pm}=\log_\alpha d_\rho^\pm$, these equations become
$$
\sum_{k=1}^n(\log_{\alpha}d_{a_{ik}}^-)(\log_{\alpha}d_{x_k}^-)
=
(\log_{\alpha}d_\rho^-)(\log_{\alpha}d_{x_i}^-),
\;
\sum_{k=1}^n(\log_{\alpha}d_{a_{ik}}^+)(\log_{\alpha}d_{x_k}^+)
=
(\log_{\alpha}d_\rho^+)(\log_{\alpha}d_{x_i}^+).
$$
By the logarithmic identity $\log_\alpha(u^v)=v\log_\alpha u$, they are equivalent to
$$
\prod_{k=1}^n(d_{a_{ik}}^-)^{\log_{\alpha}d_{x_k}^-}
=
(d_\rho^-)^{\log_{\alpha}d_{x_i}^-},\qquad
\prod_{k=1}^n(d_{a_{ik}}^+)^{\log_{\alpha}d_{x_k}^+}
=
(d_\rho^+)^{\log_{\alpha}d_{x_i}^+}.
$$
For the $\mu^-$ and $\mu^+$ components, \eqref{eq:PF_pm} directly yield
$$
\sum_{k=1}^n\mu_{a_{ik}}^-\mu_{x_k}^-
=
\mu_\rho^-\mu_{x_i}^-,
\qquad
\sum_{k=1}^n\mu_{a_{ik}}^+\mu_{x_k}^+
=
\mu_\rho^+\mu_{x_i}^+.
$$
Thus, all five coordinate equations of the fuzzy eigenvalue equation are satisfied. By Definition~\ref{def:explicit_eigenvalue2}, it follows that
$$
\tilde{\bm{A}}\tilde{\bm{x}}
=
\tilde{\rho}\tilde{\bm{x}}.
$$
Hence, $\tilde{\rho}$ is a Gaussian PDMF fuzzy eigenvalue of $\tilde{\bm{A}}$.

It remains to establish uniqueness. The core component $\rho$ is uniquely determined as the Perron eigenvalue $\rho(A)$ of the irreducible nonnegative matrix $A$. By Assumption~\ref{assump:bmA}, the eigenvalues $\theta_{d^-}$, $\theta_{d^+}$, $\theta_{\mu^-}$, and $\theta_{\mu^+}$ are uniquely determined as the real eigenvalues with the largest real parts of $L_A^-$, $L_A^+$, $M_A^-$, and $M_A^+$, respectively. Consequently,
$$
d_\rho^-=\alpha^{\theta_{d^-}},\qquad
d_\rho^+=\alpha^{\theta_{d^+}},\qquad
\mu_\rho^-=\theta_{\mu^-},\qquad
\mu_\rho^+=\theta_{\mu^+}
$$
are uniquely determined. Therefore, all five components of $\tilde{\rho}$ are uniquely determined, and hence $\tilde{\rho}$ is the unique Gaussian PDMF fuzzy eigenvalue constructed from the Perron eigenvalue of $A$ and the dominant real eigenvalues specified in Lemma~\ref{lem:noncore_spectral}.
\end{proof}

\section{Pairwise comparison matrix}\label{sec:PCM}
In this section, we first review the definition of pairwise comparison matrices in classical AHP introduced by Saaty \cite{Saaty1977,Saaty1980book}. We then extend this concept to Gaussian PDMF fuzzy numbers, allowing pairwise comparison judgments to capture richer information about the relative importance of criteria than conventional crisp values. Subsequently, we give the ratio scales of the  reciprocal pairwise comparison matrix, which can be seen as the baseline of the comparison matrix. As a fuzzy counterpart of classical AHP, we introduce the fuzzy consistency index (FCI) and fuzzy consistency ratio (FCR) for comparison matrices with entries in Gaussian PDMF space.

\subsection{Definitions}
In classical AHP, a pairwise comparison matrix of $n$ objects $x_1,\cdots,x_n$ is a positive square matrix $A=(a_{ij})$ whose elements $a_{ij}$ are numbers expressing the intensity of importance of object $x_i$ over object $x_j$. When object $x_i$ is more important than object $x_j$, $a_{ij}$ is selected to be an integer value from $\{1,2,\dots,9\}$, expressing the intensity of importance of one object over another one. When object $x_j$ is more important than object $x_i$, the reciprocal value is assigned, so that $a_{ji}=1/a_{ij}$. $A$ is called  consistent if $a_{ij}a_{jk}=a_{ik}$ for all $i,j,k=1,\dots,n$. 

We now extend the range of possible values of $a_{ij}$ from crisp numbers to fuzzy numbers. Our new definitions based on Gaussian PDMF space $X$ are given as follows:
\begin{definition}\label{FuzzyRPCM}
    A {\bf pairwise comparison matrix} of $n$ objects $x_1,\cdots,x_n$ is a fuzzy square matrix $\tilde{\bm{A}}=(\tilde{a}_{ij})$ whose elements $\tilde{a}_{ij}$ are fuzzy numbers expressing the intensity of importance of object $x_i$ over object $x_j$. We assume that,  when object $x_i$ is more important than object $x_j$, element $\tilde{a}_{ij}$ is assigned a Gaussian PDMF fuzzy number  
\begin{equation}\label{def:positivityFN}
   \tilde{a}_{ij}\=\langle a_{ij};d^-_{a_{ij}}, d^+_{a_{ij}},\mu^-_{a_{ij}},\mu^+_{a_{ij}}\rangle \qquad \hbox{with}\qquad a_{ij}>1. 
\end{equation} 
When object $x_j$ is more important than object $x_i$, $\tilde{a}_{ij}$ is assigned to
\begin{equation}\label{def:reciprocalFN}
   \tilde{a}_{ij}\=\langle a_{ij};d^-_{a_{ij}}, d^+_{a_{ij}},\mu^-_{a_{ij}},\mu^+_{a_{ij}}\rangle \qquad \hbox{with}\qquad 0<a_{ij}<1. 
\end{equation} 

$\tilde{\bm{A}}$ is a {\bf reciprocal matrix} if $\tilde{a}_{ij}\tilde{a}_{ji}=\tilde{1}$.  $\tilde{\bm{A}}$ is called {\bf consistent} if $\tilde{a}_{ij}\tilde{a}_{jk}=\tilde{a}_{ik}$ for all $i,j,k=1,\dots,n$. 
\end{definition}

When object $x_i$ is more important than object $x_j$, the core value of $\tilde{a}_{ij}$ is larger than $1$. Consequently, it is reasonable to assign the inverse $\tilde{a}_{ij}^{-1}$ to $\tilde{a}_{ji}$ if $\tilde{\bm{A}}$ is reciprocal. The following proposition is to ensure the positivity of the range of the support of all comparison fuzzy numbers for the reciprocal matrix.
\begin{proposition}\label{pro:positivityFN}
Let $\tilde{\bm{A}}=(\tilde{a}_{ij})$ be a reciprocal matrix over $X$. If $0<d^-_{a_{ij}}<1$ for every pair  $i\neq j$ with $a_{ij} \geq 1$,  then there exists a base $0<\alpha<1$ such that all elements of $\tilde{\bm{A}}$ have  nonnegative left endpoints, i.e., $a_{ij}-d^-_{a_{ij}}>0$ holds for all $i,j$. 
\end{proposition}

\begin{proof}
We need to verify the positivity condition one by one. 

All diagonal entries $\tilde{a}_{ii}=\langle 1;\alpha,\alpha,1,1\rangle$ have positive left endpoints because $0<\alpha<1$.

We first consider an entry with $a_{ij}\geq1$ for $i\neq j$. If $a_{ij}=1$, the assumption $0<d^-_{a_{ij}}<1$ gives
$$
a_{ij}-d^-_{a_{ij}}=1-d^-_{a_{ij}}>0.
$$
If $a_{ij}>1$, then $a_{ij}>1>d^-_{a_{ij}}$, so
$$
a_{ij}-d^-_{a_{ij}}>0.
$$

Now we consider a reciprocal pair. For the core $a_{ij}=1$, the inverse core is also $1$. By reciprocity formula \eqref{inverse:x} and the fact that $\ln d^-_{a_{ij}}<0$, we have
$$
d^-_{a_{ji}}=\exp\!\left(\frac{(\ln\alpha)^2}{\ln d^-_{a_{ij}}}\right)<1.
$$
Hence, the left endpoint $1-d^-_{a_{ji}}>0$.

We now only need to treat pairs $(i,j)$ with $a_{ij}>1$. The reciprocal left endpoint is positive if and only if
\begin{equation}\label{ineq:leftend}
  \frac{1}{a_{ij}}-d^-_{a_{ji}}>0
\iff
e^{-w}-\exp\!\left(-\frac{u^2}{v}\right)>0
\iff
u^2>vw.  
\end{equation}
Here, 
$$
u=-\ln\alpha>0,\qquad v=-\ln d^-_{a_{ij}}>0,\qquad w=\ln a_{ij}>0.
$$
Inequality \eqref{ineq:leftend} holds by taking 
$$
0<\alpha<\min_{i\neq j,\,a_{ij}>1}\alpha_*(a_{ij},d^-_{a_{ij}})\quad \hbox{with}\quad \alpha_*(a_{ij},d^-_{a_{ij}}) :=
\exp\!\left(-\sqrt{(-\ln d^-_{a_{ij}})\ln a_{ij}}\right).
$$
Hence, the support of every entry of $\tilde{\bm{A}}$ has a positive left endpoint by taking $\alpha$ sufficiently small.
\end{proof}
The spread and shape parameters $d^-_{a_{ij}}, d^+_{a_{ij}},\mu^-_{a_{ij}},\mu^+_{a_{ij}}$ are associated with the fuzzy judgments. They can be determined through expert assessments or selected according to the parameter-setting procedure. See detailed description in Appendix \ref{obtain gpdmf}. It is worth noting that the ``equal importance" is fixed as $\tilde{1}=\langle 1;\alpha,\alpha,1,1\rangle$, since this element must serve as the multiplicative identity under the proposed Gaussian PDMF algebra. The scale in  Table \ref{scale} shows Saaty's numerical judgments with their Gaussian PDMF representations and corresponding linguistic terms. Interested readers may replace the scale with the necessary assumptions satisfied by other common fuzzy number types, such as the $5$-level scale based on triangular fuzzy numbers or the $7$-level scale. 
\begin{table}[htbp]
  \centering
  \setlength{\tabcolsep}{3pt}
  \renewcommand{\arraystretch}{0.9}
  \small 
  \caption{Scale}\label{scale}
\begin{tabular}{cll}
\hline
    Saaty's Number & Gaussian PDMF & Linguistic term \\
\hline
   1 & $\tilde{1}=\langle1;\alpha,\alpha,1,1\rangle$ & Equal importance \\
    2 & $\tilde{2}=\langle2;d^-_{2},d^+_{2},\mu^-_{2},\mu^+_{2}\rangle$ & Between equal and moderate importance \\
    3 & $\tilde{3}=\langle3;d^-_{3},d^+_{3},\mu^-_{3},\mu^+_{3}\rangle$ & Moderate importance \\
    4 & $\tilde{4}=\langle4;d^-_{4},d^+_{4},\mu^-_{4},\mu^+_{4}\rangle$ & Between moderate and strong importance \\
    5 & $\tilde{5}=\langle5;d^-_{5},d^+_{5},\mu^-_{5},\mu^+_{5}\rangle$ & Strong importance \\
    6 & $\tilde{6}=\langle6;d^-_{6},d^+_{6},\mu^-_{6},\mu^+_{6}\rangle$ & Between strong and very strong importance \\
    7 & $\tilde{7}=\langle7;d^-_{7},d^+_{7},\mu^-_{7},\mu^+_{7}\rangle$ & Very strong importance \\
    8 & $\tilde{8}=\langle8;d^-_{8},d^+_{8},\mu^-_{8},\mu^+_{8}\rangle$ & Between very strong and extreme importance \\
    9 & $\tilde{9}=\langle9;d^-_{9},d^+_{9},\mu^-_{9},\mu^+_{9}\rangle$ & Extreme importance \\
\hline
\end{tabular}
\end{table}

To provide the invertibility  of the entries of the comparison matrix $\tilde{\bm{A}}$, we introduce the following subset of $X$.
\begin{definition}\label{def:positiveUnit}
 Define the set of core-positive invertible Gaussian PDMF fuzzy numbers by 
\begin{equation}\label{positiveUB}
        U^+(X)\=\{\tilde{x}\in X \mid x>0,d^-_x\neq1,d^+_x\neq1,\mu^-_x\neq0,\mu^+_x\neq 0\}.
\end{equation}
\end{definition}

\subsection{Ratio scales}
We start out with the assumption that the ratio scale of the pairwise comparison matrix $\tilde{\bm{A}}$ is given by the fuzzy  vector 
\begin{equation}
    \tilde{\bm{\omega}}=(\tilde{\omega}_1,\tilde{\omega}_2,\ldots,\tilde{\omega}_n)^T, \qquad\hbox{with} \qquad \tilde{\omega}_i=\langle\omega_i;d^-_{\omega_i},d^+_{\omega_i},\mu^-_{\omega_i},\mu^+_{\omega_i}\rangle.
\end{equation}
Here $\tilde{\omega}_i$ is the fuzzy weight of the $i$-th object $A_i$. The pairwise comparison matrix may be represented by the following fuzzy matrix
\begin{equation}\label{fuzzyA}
    \tilde{\bm{A}}=
\begin{array}{c|cccc}
 & A_1 & A_2 & \cdots & A_n \\
\hline
A_1 & \tilde{\omega}_1/\tilde{\omega}_1 & \tilde{\omega}_1/\tilde{\omega}_2 & \cdots & \tilde{\omega}_1/\tilde{\omega}_n \\
A_2 & \tilde{\omega}_2/\tilde{\omega}_1 & \tilde{\omega}_2/\tilde{\omega}_2 & \cdots & \tilde{\omega}_2/\tilde{\omega}_n \\
\vdots & \vdots & \vdots & & \vdots \\
A_n & \tilde{\omega}_n/\tilde{\omega}_1 & \tilde{\omega}_n/\tilde{\omega}_2 & & \tilde{\omega}_n/\tilde{\omega}_n
\end{array}
\end{equation}
  We give the following theorem for the comparison matrix $\tilde{\bm{A}}$:
\begin{theorem}\label{CompA}
    Assume that the fuzzy core-positive vector $\tilde{\bm{\omega}}$ satisfies
    $$
     \sum_{i=1}^n\tilde{\omega}_i=\tilde{1} \qquad\hbox{with}\quad \tilde{\omega}_i\in U^+(X), \quad i=1,\cdots,n.
    $$
Then the fuzzy matrix $\tilde{\bm{A}}$ generated by $\tilde{\bm{\omega}}$ as in \eqref{fuzzyA} is a consistent  reciprocal matrix under the Gaussian-PDMF algebra, i.e.,
 \begin{equation}
    \tilde{a}_{ji}=
    \tilde{1}/\tilde{a}_{ij},
    \quad \tilde{a}_{ij}\tilde{a}_{jk}=\tilde{a}_{ik}, \qquad\forall\;i,j,k=1,\dots,n. 
 \end{equation}
 Especially, 
 $$
\tilde{a}_{ii}=\langle1;\alpha,\alpha,1,1\rangle, \quad \forall \quad i=1,\cdots,n.
 $$
\end{theorem}
\begin{proof}
It's straightforward since $X$ is a communicative ring with identity $\tilde{1}$ as stated in Theorem $3.2$ of \cite{MR4851866}. 
\end{proof}

We now restore the fuzzy weights of the $n$ objects via the consistent matrix $\tilde{\bm{A}}$. 
The following theorem provides a normalized row-sum method to recover the fuzzy weight vector from the consistent matrix.
\begin{theorem}\label{recoverscale} 
Let $\tilde{\bm{1}}$  be the all-one vector $(\tilde{1},\cdots,\tilde{1})^T$.  Assume that $\tilde{A}=(\tilde{a}_{ij})_{n\times n}$ is a consistent matrix on $U^+(X)$
    satisfying 
    $$
\tilde{S}=(\tilde{\bm{A}}\tilde{\bm{1}})^T\tilde{\bm{1}}\in U^+(X).
    $$
Then, the normalized vector
$
\tilde{\bm{\omega}}=\tilde{\bm{A}}\tilde{\bm{1}}/\tilde{S}
$
is well-defined on $X^n$ and is an exact eigenvector of $\tilde{\bm{A}}$ associated with the eigenvalue $\tilde{n}=\langle n;\alpha^n,\alpha^n,n,n\rangle$. In particular,
    $$
        \tilde{\bm{A}}\tilde{\bm{\omega}}=\tilde{n}\tilde{\bm{\omega}},
        \qquad
        \tilde{\bm{\omega}}^T\tilde{\bm{1}}=\tilde{1}.
    $$
\end{theorem}
\begin{proof} Clearly, the diagonal elements of $\tilde{\bm{A}}$ are $\tilde{1}$ by $\tilde{a}_{ii}=\tilde{a}_{ii}\tilde{a}_{ii}$ and the cancellation law on $U^+(X)$.  Moreover, consistency induces reciprocity since $\tilde{a}_{ij}\tilde{a}_{ji}=\tilde{a}_{ii}=\tilde{1}$. 

We now construct the normalized weight vector. Fix an arbitrary reference index $r\in\{1,\ldots, n\}$ and define
$$
    \tilde{u}_i=\tilde{a}_{ir},\qquad \tilde{v}_j=\tilde{a}_{rj}.
$$
By consistency,
$$
    \tilde{a}_{ij}=\tilde{a}_{ir}\tilde{a}_{rj}=\tilde{u}_i\tilde{v}_j.
$$
Taking $j=i$ in the consistency relation $\tilde{a}_{ir}\tilde{a}_{ri}=\tilde{a}_{ii}=\tilde{1}$,
we obtain $\tilde{v}_i=\tilde{a}_{ri}=\tilde{u}_i^{-1}$. Therefore, 
$$
    \tilde{a}_{ij}=\tilde{u}_i\tilde{u}_j^{-1}.
$$
Since $\tilde{S}$ is invertible, it holds
$$
    \frac{\tilde{\bm{A}}\tilde{\bm{1}}}{(\tilde{\bm{A}}\tilde{\bm{1}})^T\tilde{\bm{1}}}
    =\frac{\left(\frac{\tilde{1}}{\tilde{u}_1}+\cdots+\frac{\tilde{1}}{\tilde{u}_n}\right)(\tilde{u}_1,\cdots,\tilde{u}_n)^T}{\left(\frac{\tilde{1}}{\tilde{u}_1}+\cdots+\frac{\tilde{1}}{\tilde{u}_n}\right)(\tilde{u}_1+\cdots+\tilde{u}_n)}
    =\frac{\tilde{1}}{\sum_{i=1}^n\tilde{u}_i}(\tilde{u}_1,\cdots,\tilde{u}_n)^T.
$$
Here we used that $\left(\frac{\tilde{1}}{\tilde{u}_1}+\cdots+\frac{\tilde{1}}{\tilde{u}_n}\right)\neq\tilde{0}$ and is invertible, which is guaranteed by
$\tilde{S}\in U^+(X)$. Thus, $\tilde{\bm{\omega}}=\frac{\tilde{\bm{A}}\tilde{\bm{1}}}{\tilde{S}}$, which is precisely the normalized form of the constructed vector $\tilde{\bm{u}}$.

Finally, the verification of the eigenvalue equation is straightforward. For each $i=1,\cdots,n$, we have
$$
    (\tilde{\bm{A}}\tilde{\bm{\omega}})_i
    =\sum_{j=1}^n\tilde{a}_{ij}\tilde{\omega}_j
    =\sum_{j=1}^n
  \tilde{u}_i\tilde{u}_j^{-1}
  \tilde{u}_j{(\tilde{u}_1+\cdots+\tilde{u}_n)}^{-1}
  =\tilde{n}
  \tilde{u}_i{(\tilde{u}_1+\cdots+\tilde{u}_n)}^{-1}
  =\tilde{n}
  \tilde{\omega}_i.
$$
Hence,
$$
\tilde{\bm{A}}\tilde{\bm{\omega}}
=\tilde{n}\tilde{\bm{\omega}}.
$$
Moreover,
$$
    \sum_{i=1}^n\tilde{\omega}_i
    =\sum_{i=1}^n\frac{\tilde{u}_i}{\sum_{k=1}^n\tilde{u}_k}
    =\frac{\sum_{i=1}^n\tilde{u}_i}{\sum_{k=1}^n\tilde{u}_k}
    =\tilde{1}.
$$
This completes the proof. 
\end{proof}
More specifically, let
$$
\tilde{w}_i
=
\langle
w_i;
d_{w_i}^-,
d_{w_i}^+,
\mu_{w_i}^-,
\mu_{w_i}^+
\rangle.
$$
Then the corresponding matrix entry is
\begin{equation}\label{eq:priority_matrix_entry}
\tilde{a}_{ij}
=
\tilde{w}_i\times\tilde{w}_j^{-1}
=
\left\langle
\frac{w_i}{w_j};
(d_{w_i}^-)^{1/\log_{\alpha} d_{w_j}^-},
(d_{w_i}^+)^{1/\log_{\alpha} d_{w_j}^+},
\frac{\mu_{w_i}^-}{\mu_{w_j}^-},
\frac{\mu_{w_i}^+}{\mu_{w_j}^+}
\right\rangle.
\end{equation}
Thus, the Gaussian PDMF parameters of a consistent matrix are jointly determined by the corresponding fuzzy priority vector.

{\bf Example.} Let $\alpha=0.1$ and consider the following Gaussian PDMF weight vector:
\begin{equation}
\tilde{\bm w}
=
\begin{pmatrix}
\tilde{w}_1\\
\tilde{w}_2\\
\tilde{w}_3
\end{pmatrix}
=
\begin{pmatrix}
\langle 0.3;0.1,0.1,1,2\rangle\\
\langle 0.5;0.1,0.1,2,3\rangle\\
\langle 0.2;0.1,0.1,3,4\rangle
\end{pmatrix}.
\end{equation}

Define the pairwise comparison matrix by
$\tilde{a}_{ij}=\tilde{w}_i/\tilde{w}_j$. Then
\begin{equation}
\tilde{\bm{A}}
=
\begin{pmatrix}
\langle1;0.1,0.1,1,1\rangle&
\langle0.6;0.1,0.1,\frac12,\frac23\rangle&
\langle1.5;0.1,0.1,\frac13,\frac12\rangle\\
\langle\frac53;0.1,0.1,2,\frac32\rangle&
\langle1;0.1,0.1,1,1\rangle&
\langle2.5;0.1,0.1,\frac23,\frac34\rangle\\
\langle\frac23;0.1,0.1,3,2\rangle&
\langle0.4;0.1,0.1,\frac32,\frac43\rangle&
\langle1;0.1,0.1,1,1\rangle
\end{pmatrix}.
\end{equation}
Moreover, the Gaussian PDMF matrix satisfies
\begin{equation}
\tilde{\bm{A}}\tilde{\bm{w}}
= 
\tilde{\lambda} \tilde{\bm{w}},
\end{equation}
where the corresponding Gaussian PDMF eigenvalue is
\begin{equation}
\tilde{\lambda}
=
\langle3;0.001,0.001,3,3\rangle
=
3\tilde{1}.
\end{equation}

\subsection{Consistency index}
We now construct the consistency index and ratio.

In the classical AHP, the pairwise comparison matrix $A$ is called {\bf consistent} if $a_{ij}a_{jk}=a_{ik}$ for all $i,j,k=1,\dots,n$. Otherwise, it is called {\bf inconsistent}. The  consistency index ({\bf CI}) is defined to measure the degree of inconsistency which is 
$$
\text{CI} = \frac{\lambda_{\max}-n}{n-1},
$$
where $\lambda_{\max}$ is the largest eigenvalue of the pairwise comparison matrix $A$. The {\bf consistency ratio} (CR) is defined as
$$
\text{CR} = \frac{\text{CI}}{\text{RI}},
$$
where RI is the random index.

In the fuzzy setting, the interpretation of inconsistency is more subtle. The corresponding tolerance criterion need not be fixed universally, but may be designed according to the specific application  and the requirements of the decision maker. Accordingly, we  use the following definition as an extension of the classical definitions above. It can be revised according to the application and the decision maker's requirements.

\begin{definition}\label{FCI}
   The {\bf fuzzy consistency index (FCI)} is defined to measure the degree of inconsistency which is  
$$
\text{FCI} = \frac{\rho(\tilde{\bm{A}})-\tilde{n}}{n-1},
$$
where $\rho(\tilde{\bm{A}})$ is given in Theorem \ref{main2}. 
\end{definition}
Note that, $\rho(\tilde{\bm{A}})$ is a Gaussian PDMF number and its core value $\lambda_{\max}=\rho(A)$ is the largest eigenvalue  of the core matrix $A$.

\begin{definition}\label{FCR}
The {\bf fuzzy consistency ratio (FCR)} is defined as
$$
\text{FCR} = \frac{\text{FCI}}{\text{RI}},
$$
where RI is the random index as the same as in the classical case.
\end{definition}
\begin{remark}
    Compared with existing fuzzy AHP consistency measures, FCI and FCR are a direct componentwise extension of Saaty's scalar CI and CR and easy to be implemented. More precisely, as far as we know, triangular, trapezoidal, intuitionistic, or hesitant fuzzy AHP models \cite{Buckley1985FSS,Chang1996EJOR,Wang2006FSS,Xu2007TFS,Xia2011TFS,Krejci2017FSS} evaluate consistency through possibility degrees, fuzzy geometric means, defuzzification, or specialized aggregation, and depend on the chosen fuzzy-number type as well as extra ranking or normalization rules. By contrast, the present definitions replace only the scalar Perron eigenvalue with the fuzzy Perron root, retain $n-1$ and RI, and propagate five parameters algebraically; their cores recover classical CI and CR. Hence, the advantage is simplicity: fewer auxiliary operators, no external ranking or defuzzification step, and a transparent connection to Saaty's framework.
\end{remark}
\section{A Gaussian PDMF Fuzzy AHP Method}\label{sec:fuzzy AHP}
The fuzzy AHP method presented below is a multi-criteria decision-making (MCDM) procedure that evaluates and ranks a finite set of alternatives under linguistic judgments, where all linguistic terms are defined within the Gaussian PDMF space (see, for instance, table \ref{scale}). 
As in classical AHP \cite{Saaty1977,Saaty1980book}, the
problem is organized as a hierarchy. 
We do not address new ranking of fuzzy numbers here: any existing ranking method may be adopted. Our focus lies on performing computations for reciprocal matrices outputting fuzzy weights.
\paragraph{The decision hierarchy and the procedure.}
Let the decision problem be structured in three levels: a goal $G$,  criteria $C=\{C_1,\dots,C_K\}$, and alternatives $A=\{A_1,\dots,A_m\}$.

For a judged pair with core $a_{ij}>1$, choose $0<d^-_{a_{ij}}<1$, together with $d^+_{a_{ij}},\mu^-_{a_{ij}},\mu^+_{a_{ij}}$ from expert estimates or Appendix~\ref{obtain gpdmf} and the reciprocal entry is generated by \eqref{inverse:x}.  According to Proposition~\ref{pro:positivityFN}, choose a sufficiently small $\alpha$ so that all entries have positive left endpoints. When this bound is satisfied, $\alpha=0.1$ may be used as a possible choice, and the unit element is $\tilde 1=\langle 1;0.1,0.1,1,1\rangle$.

The procedure is given as follows:
\begin{enumerate}[(P1)]
    \item \textbf{Transfer to Gaussian PDMF.}
    State the goal $G$, list the $K$ criteria and the $m$ alternatives. The criteria judgments are elicited by a single decision maker or by a group of $R$ experts. Each expert $E_r $ supplies a $K\times K$ fuzzy 
    matrix, either linguistic terms, triangular fuzzy numbers, trapezoidal fuzzy numbers, etc. Transfer them to Gaussian PDMF fuzzy numbers according to the Appendix.

    \item \textbf{Compute the comparison matrix.}
    For $R$ experts, the matrices are aggregated by 
    $$ 
    \bar a_{ij}=\frac1R\sum_{r=1}^R a^{(r)}_{ij},\quad \bar d^\pm_{ij}=\Big(\prod_{r=1}^R(d^\pm_{ij})^{(r)}\Big)^{1/R},\quad \bar\mu^\pm_{ij}=\frac1R\sum_{r=1}^R\mu_{ij}^{(r)\pm}.
    $$
    \item \textbf{Form the component matrices.} Write $\tilde{\bm A}=\langle A,D_A^-,D_A^+,M_A^-,M_A^+\rangle$ and set $L_A^-=\log_\alpha D_A^-$, $L_A^+=\log_\alpha D_A^+$.
    \item \textbf{Compute the fuzzy Perron pair.}
    By Theorem~\ref{main2}, obtain a fuzzy Perron eigenvalue $\rho(\tilde{\bm A})$ and a core-positive fuzzy eigenvector $\tilde{\bm w}=(\tilde w_1,\dots,\tilde w_K)^T$ such that
    $$
    \rho(\tilde{\bm A})=\big\langle\rho(A);\,\alpha^{\theta_{d^-}},\alpha^{\theta_{d^+}},\theta_{\mu^-},\theta_{\mu^+}\big\rangle,\qquad \tilde{\bm A}\tilde{\bm w}=\rho(\tilde{\bm A})\,\tilde{\bm w}. 
    $$
    \item \textbf{Normalize the priorities.} Normalize the fuzzy priority vector\footnote{An alternative method is to replace $\tilde w_i$ with $w_i$, while preserving the widths and shapes, depending on the specific problem and expert needs.}
    $$ 
    \tilde\omega_i=\frac{\tilde w_i}{\sum_{j=1}^{K}\tilde w_j}. 
    $$
    \item \textbf{Check consistency.} Compute 
    $$ 
    \mathrm{FCI}=\frac{ \rho(\tilde{\bm A})- K \tilde 1}{K-1}, \qquad
    \mathrm{FCR}=\frac{\mathrm{FCI}}{\mathrm{RI}}. 
    $$
The cores reproduce $\mathrm{CI}=(\lambda_{\max}-K)/(K-1)$ and $\mathrm{CR}=\mathrm{CI}/\mathrm{RI}$; if the core $\mathrm{CR}>0.1$, the judgments are revised before proceeding\footnote{The acceptance criterion may vary by the decision experts according to the application context.}.

\item \textbf{Synthesize the global scores.} The global fuzzy evaluation of alternative $A_i=(\tilde p_{i1},\cdots,\tilde p_{iK})$ is the weighted fuzzy sum 
$$ 
\tilde s_i=\sum_{k=1}^{K}\tilde\omega_k\,\tilde p_{ik}, 
$$
where addition and multiplication follow Definition~\ref{def:operation}.

\item \textbf{Rank the alternatives.} Rank the alternatives by applying an appropriate existing method for ranking fuzzy numbers, selected according to the decision context. The ranking procedure is independent of the spectral derivation of the weights and is therefore not specified here.
\end{enumerate}

\paragraph{Division of degenerate elements.}
Whenever a quotient $\tilde x/\tilde y$ is formed, the five coordinates are divided componentwise, with the following conventions for the divisor $\tilde y=\langle y;d_y^-,d_y^+,\mu_y^-,\mu_y^+\rangle$:
\begin{itemize}
\item If $\mu_y^-=0$ (dimension 4), the quotient shape $\mu^-$ is taken as $0$; if $\mu_y^+=0$ (dimension 5), the quotient shape $\mu^+$ is taken as $0$. In these cases the corresponding coordinate of the zero element is inherited by the quotient, instead of forming $1/0$.
\item If $d_y^-=1=\alpha^0$ (dimension 2), the quotient left width is taken as $1$; if $d_y^+=1=\alpha^0$ (dimension 3), the quotient right width is taken as $1$. This replaces the inverse-width expression $\alpha^{1/\log_\alpha d_y^\pm}$, which is undefined when $\log_\alpha d_y^\pm=0$.
\end{itemize}
Under these conventions the quotient remains in $X$, and reciprocity $\tilde a_{ij}\tilde a_{ji}=\tilde 1$ continues to hold in the degenerate cases; the standard inverse formula \eqref{inverse:x} applies whenever the divisor is non-degenerate.

\section{Summary and further comments}\label{sec:conclusions}

In  summary, our research establishes the fuzzy matrix algebra with fuzzy elements in Gaussian PDMF space $X$, such as determinant, eigenvalues, eigenvectors and spectra of square fuzzy matrices. A fuzzy Perron--Frobenius-type theorem is given and the consistency analysis of fuzzy reciprocal matrices is formulated. A fuzzy AHP method is then proposed that generalizes Saaty's axiomatic foundation to a broader setting, allowing linguistic judgments to be  directly presented and manipulated within an operational fuzzy algebraic space.

The ring structure of $X$ enables further fuzzy matrix analysis to draw on tools from classical matrix analysis, such as perturbation, ordering, module theory, and so on. Nevertheless, the theory of fuzzy matrix algebra remains insufficiently developed, and further investigation is needed for future research. 

Fuzzy numbers in $X$ can also be approximated by other kinds of fuzzy numbers such as triangular and trapezoidal fuzzy numbers. It provides a possible connection between the present Gaussian PDMF framework and existing fuzzy AHP methods, and the relationship between these approximations and the algebraic operations requires further study.

The choice of ranking methods for fuzzy scores is a separate problem, independent of the spectral derivation of the weights. Different ranking rules may induce different preference orders, and this direction remains open. 
\appendix

\section{Appendix}
\subsection{Obtain Gaussian PDMF Fuzzy Numbers}\label{obtain gpdmf}
Here we show the way to construct Gaussian PDMF fuzzy numbers (\cite{patent1}). 

When experts engage in modeling, they may consider that ``poor'' corresponds to ``approximately 2''. Here is an example of obtaining ``approximately $2$'' with the following procedure:
\begin{enumerate}[(1)]
    \item It is a Gaussian PDMF with $(\tan, p(\cdot,\mu))$, so $\tilde{2}=\langle x;d^-_x,d^+_x,\mu^-_x,\mu^+_x\rangle$ (see formula (2.2) in \cite{MR5018340});
    \item The membership degree of $2$ is $1$, so $x=2$;
    \item It must be zero outside the interval $[0,5]$, so $d^-_x=2$ and $d^+_x=3$;
    \item The membership degree of $1$ is $0.35$, so $\mu^-_x=0.5$;
    \item The membership degree of $3$ is $0.4$, so $\mu^+_x=0.5$.
\end{enumerate}
Consequently, the Gaussian PDMF of $\tilde{2}$ is given by $\langle2;2,3,0.5,0.5\rangle$. Or equivalently, the linguistic term ``Between equal and moderate importance'' is given by $\tilde{2}$.

\subsection{Mapping between classical and Gaussian PDMF fuzzy numbers}
Let $\Phi$ be the standard normal distribution function. For support $[u,v]$, core $x_0$, and control points $P=(p,h)$ and $Q=(q,h)$, the Gaussian PDMF parameters are
\begin{equation}\label{app:control_inversion}
\begin{aligned}
d^-&=x_0-u, & d^+&=v-x_0,\\
\mu^-&=\tan\!\left(\frac{\pi(p-u)}{d^-}-\frac{\pi}{2}\right)-\Phi^{-1}(h), &
\mu^+&=\tan\!\left(\frac{\pi(v-q)}{d^+}-\frac{\pi}{2}\right)-\Phi^{-1}(h).
\end{aligned}
\end{equation}

\paragraph{Triangular fuzzy numbers.}
For $T_{\triangle}=(a,b,c)$, take $x_0=b$, $u=a$, $v=c$, and
$$
p=\frac{a+b}{2},\qquad q=\frac{b+c}{2},\qquad h=\frac12.
$$
Then \eqref{app:control_inversion} gives
$$
T_{\triangle}=(a,b,c)\quad\longmapsto\quad
\tilde x_{\triangle}=\langle b;\,b-a,\,c-b,\,0,\,0\rangle.
$$
In particular, $(1,2,3)\mapsto\langle2;1,1,0,0\rangle$.

\paragraph{Trapezoidal fuzzy numbers.}
For $T_{\mathrm{trap}}=(a,b,c,d)$, take
$$
x_0=\frac{b+c}{2},\qquad d^-=x_0-a,\qquad d^+=d-x_0,
$$
and use the control points
$$
p=b+\frac{c-b}{4},\qquad q=c-\frac{c-b}{4},\qquad h=0.99.
$$
The shapes $\mu^\pm$ follow from \eqref{app:control_inversion} with $u=a$ and $v=d$. For example,
$$
(1,2,4,5)\quad\longmapsto\quad
\langle3;\,2,\,2,\,-1.3263,\,-1.3263\rangle.
$$

\begin{figure}[htbp]
\centering
\begin{minipage}[t]{0.32\textwidth}
\centering
\includegraphics[width=\linewidth]{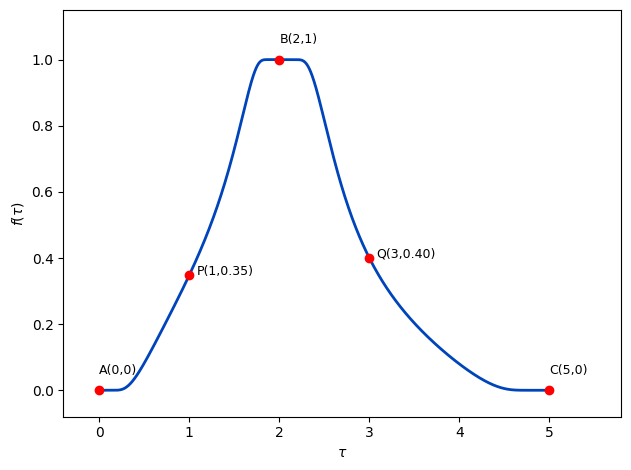}
\caption{Gaussian PDMF of ``Between equal and moderate importance", or $\tilde{2}$}
\label{fig:pdmf_apro2}
\end{minipage}\hfill
\begin{minipage}[t]{0.32\textwidth}
\centering
\includegraphics[width=\linewidth]{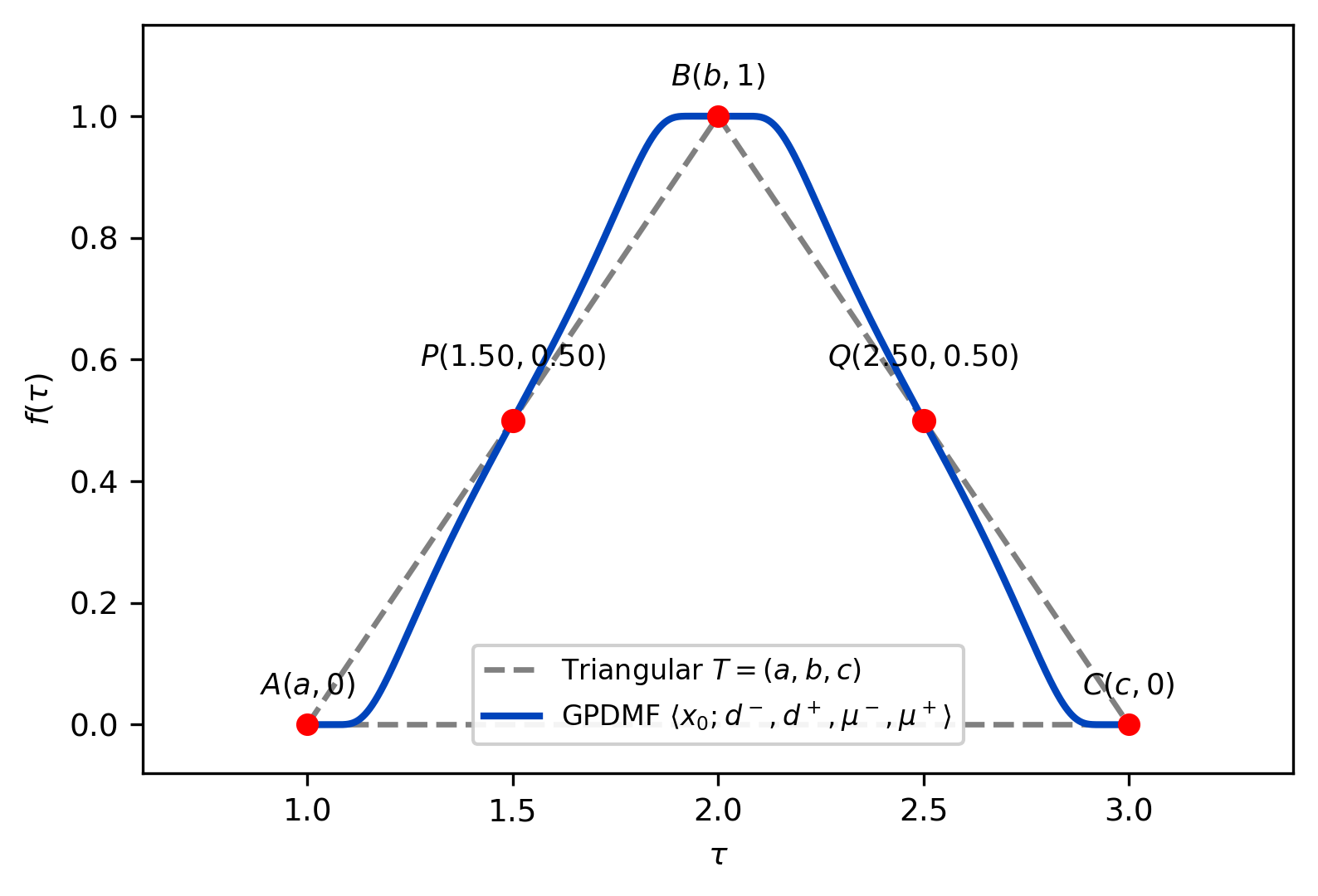}
\caption{Triangular fuzzy number $T_{\triangle}=(1,2,3)$ and Gaussian PDMF fuzzy number $\langle2;1,1,0,0\rangle$.}
\label{fig:triangular_map}
\end{minipage}\hfill
\begin{minipage}[t]{0.32\textwidth}
\centering
\includegraphics[width=\linewidth]{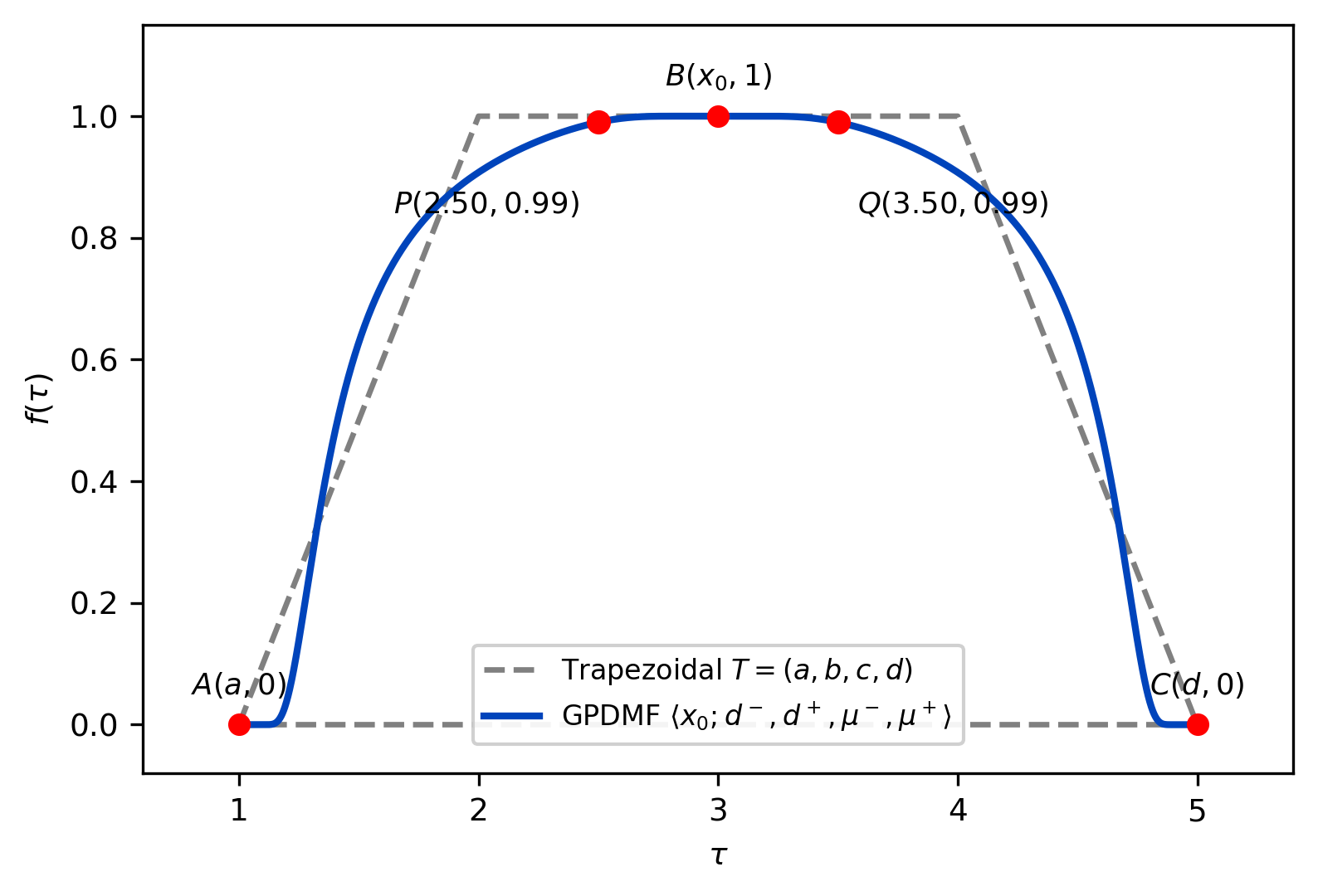}
\caption{Trapezoidal FN $T_{\mathrm{trap}}=(1,2,4,5)$ and Gaussian PDMF FN using control points at membership degree $0.99$.}
\label{fig:trapezoidal_map}
\end{minipage}
\end{figure}

Figures~\ref{fig:triangular_map} and \ref{fig:trapezoidal_map} show the original membership functions by gray dashed segments and their GPDMF approximations by solid blue curves. The red points $A,B,C$ mark the support and core, and $P,Q$ mark the control points.
\bibliography{fahp-final}
\end{document}